%% file: asilomar_paper_v4.tex
\documentclass[conference]{IEEEtran}
\IEEEoverridecommandlockouts

\usepackage{cite}
\usepackage{amsmath,amssymb,amsfonts,amsthm}
\usepackage{graphicx}
\usepackage{tikz}
\usepackage{textcomp}
\usepackage{xcolor}

\theoremstyle{plain}
\newtheorem{theorem}{Theorem}

\newtheorem{proposition}[theorem]{Proposition}

\newcommand{\Hc}{\mathcal{H}}
\newcommand{\Cc}{\mathcal{C}}
\newcommand{\R}{\mathbb{R}}

\newcommand{\nrm}[1]{\lVert #1 \rVert}
\newcommand{\ip}[2]{\langle #1, #2 \rangle}
\newcommand{\fstar}{f^*}
\newcommand{\fh}{\hat{f}}
\newcommand{\gh}{\hat{g}}
\newcommand{\lam}{\lambda}
\newcommand{\PC}{P_{\Cc}}
\newcommand{\deff}{d_{\mathrm{eff}}}

\DeclareMathOperator*{\argmin}{arg\,min}

\input{commands.tex}

\renewcommand{\hat}{\widehat}

\begin{document}

\title{Forgetting in Continual Kernel Ridge Regression with a Fixed Coreset}

\author{\IEEEauthorblockN{Sean Hung, Adrian Candocia, and Mark A.\ Davenport}
\IEEEauthorblockA{\textit{Electrical \& Computer Engineering} \\
\textit{Georgia Institute of Technology}\\
Atlanta, Georgia \\
\{sean.hung,acandocia3,mdav\}@gatech.edu}
}

\maketitle

\begin{abstract}
In continual learning, a model is trained on a sequence of tasks with the goal of adapting to new tasks while retaining performance on previous ones. When performance on a previous task deteriorates after training on subsequent tasks, this is called \emph{catastrophic forgetting} --- one of the central challenges in continual learning. Recent work has analyzed forgetting in the context of overparameterized linear regression through the lens of orthogonal projections. We extend this picture to kernel ridge regression, where a na\"ive continual learner must retain every data point it encounters. We show that each step of the kernel learner is a damped projection and that, when tasks are revisited cyclically, the learner converges geometrically to the minimum-norm interpolant of all the data, so that its forgetting vanishes. We then study a \emph{coreset learner} that represents its function on $m$ data points. Restricting to the coreset changes the geometry in one essential way: inside the coreset span the tasks' best fits no longer share a common point, so the learner settles into a cycle of $T$ functions rather than converging. We show that a coreset built one task at a time keeps this cycle within a neighborhood of the minimum-norm interpolant.
\end{abstract}


\section{Introduction}
In \emph{continual learning}, tasks arrive one at a time, each with its own data, and a single model is trained on each in turn: the model for task $t$ is trained on the data of task $t$ starting from, or penalized toward, the model for task $t-1$. The goal of continual learning is then to fit each new task without incurring a loss in performance on previous ones. However, it is frequently observed that optimizing sequentially can lead to dramatic degradation of performance on earlier tasks, a phenomenon known as \emph{catastrophic forgetting}~\cite{evron2022catastrophic,wang2024survey}.

The simplest model in which this appears is overparameterized linear regression: task $t$ has $n<d$ points, the rows of $X_t\in\R^{n\times d}$, with labels $y_t = X_tw^*$ from a common weight vector, and the learner trains to convergence on each task in turn by gradient descent from $w_{t-1}$. The loss on task~1 is zero immediately after training, but can grow as the model is updated for other tasks. Many practical remedies have been explored to mitigate this forgetting~\cite{wang2024survey}. Our interest is in why it happens and how bad it can be, which has been studied extensively in the linear case~\cite{evron2022catastrophic,ding2024understanding,schliserman2025better,peng2026continual}. In this setting, gradient descent from $w_{t-1}$ converges to the orthogonal projection of $w_{t-1}$ onto the solution set $\{w : X_tw = y_t\}$ of the current task. The learner therefore performs a sequence of orthogonal projections~\cite{evron2022catastrophic}, and since every solution set passes through $w^*$, the iterates converge. The speed of convergence and degree of forgetting are governed by the (principal) angles between these solution sets: nearly parallel sets barely move the iterate, while large angles promote rapid convergence.

A natural question is whether we can extend these results from the linear case to more complex nonlinear regimes. Kernel methods represent the simplest step in this direction. Kernel ridge regression (KRR) is linear regression in a reproducing kernel Hilbert space (RKHS), and the learned function is a weighted sum of kernels centered at the data, $f(x) = \sum_i\alpha_ik(x,x_i)$. Our aim in this paper is to ask if the linear framework for analyzing forgetting in continual learning can be extended to this setting. We will see that in a certain sense this is quite direct; the orthogonal projections in the linear setting become (damped) projections in the RKHS, resulting in a very similar analytical framework.  However, the KRR setting raises a memory problem that the linear setting does not: a linear model is a vector $w$ of fixed length no matter how much data is encountered, whereas a kernel learner that keeps a term at every point it has encountered requires memory that grows with the data. We address this with a \emph{coreset learner} that represents its function on a subset of only $m$ data points. Combining KRR with a coreset for continual learning was proposed in \cite{derakhshani2021kernel}, where each task receives its own kernel classifier built from a small stored subset of that task's samples. We instead study a single regression function that is updated on every task and represented on one fixed coreset.

Our analysis follows the setting of \cite{evron2022catastrophic}: the data of each task are fixed, the tasks are jointly realizable, and both error and forgetting are measured on the data themselves. We first show that continual KRR is a sequence of \emph{damped} projections, which reduces to the alternating projections of \cite{evron2022catastrophic} as the ridge parameter vanishes. When tasks are revisited cyclically, the learner converges geometrically to the minimum-norm interpolant of all the data, and its forgetting vanishes (Theorem~\ref{thm:full}). We then turn to the coreset learner, which applies the same algorithm with the regression function restricted to the span of the kernels at the coreset points. Under this restriction the tasks can no longer be fit simultaneously, and the learner settles into a cycle of $T$ functions, one per task, instead of converging (Fig.~\ref{fig:geom}). The size of this cycle is governed by how well the coreset represents each task, which standard results on Nystr\"om sampling allow us to control (Proposition~\ref{thm:coreset-size}). This leads to bounds on the error of the coreset learner (Theorem~\ref{thm:coreset-err}) and on its forgetting (Theorem~\ref{thm:coreset-fgt}).

\section{Continual Kernel Ridge Regression}\label{sec:ckrr}
\subsection{Problem and Definitions}
Let $k$ be a positive-definite kernel on an input space $\mathcal X$, and let $\Hc$ denote its RKHS, with inner product $\ip\cdot\cdot$ and norm $\nrm\cdot$, so that $f(x) = \ip{f}{k(\cdot,x)}$ for every $f\in\Hc$. We will assume that $k(x,x)$ is bounded and set $\kappa^2 := \sup_x k(x,x).$  Note that this implies that $|f(x)|\le\kappa\nrm f$ for every $f\in\Hc$. 

Following \cite{evron2022catastrophic}, we consider the fixed-design setting with a finite collection of $T$ tasks.
Formally, a task $\tau \in \{1,2,\ldots,T\}$ is a deterministic pair of inputs and labels $(X_\tau, y_\tau)$ with $X_\tau = \{ x_{\tau,1}, \ldots, x_{\tau,n_{\tau}} \}$, where $x_{\tau,i}$ denotes the $i^{\text{th}}$ input for task $\tau$, and similarly $y_\tau \in \bbR^{n_\tau}$ is a vector of labels whose entries $y_{\tau, i}$ are the corresponding labels. 
We also define $\calA_\tau : \calH \to \bbR^{n_\tau}$ as the sampling operator for task $\tau$, i.e., $(\calA_\tau f)_i := f(x_{\tau, i})$ for all $i \in \{1,2, \ldots, n_\tau\}$. We let $N := \sum_{\tau}n_\tau$ denote the total size of the data set across all tasks.
We also adopt the key assumption from \cite{evron2022catastrophic} that	the tasks are \emph{jointly realizable}: there exists $f \in \calH$ such that $y_{\tau} = \calA_\tau f$ simultaneously for all $\tau$.
Note that when the kernel is strictly positive definite (e.g., the Gaussian kernel), joint realizability holds as long as no input appears with two different labels.

With slight abuse of notation, we shall use $\tau(t)$ to denote the task presented at step $t$ according to some task ordering.
We are primarily interested in two quantities: the \emph{in-sample prediction error} and the \emph{forgetting}.
We use 
\begin{equation*}
    L_{\tau}(f) := \frac{1}{n_\tau} \norm[2]{y_\tau - \calA_\tau f}^2
\end{equation*}
to denote the in-sample error on task $\tau$ and define the forgetting as \cite{lopezpaz2017gradient,peng2026continual}
\begin{equation}\label{eq:bwt}
  F(t) := \frac1{t-1}\sum_{s=1}^{t-1} \, \left(L_{\tau(s)}(f_t)-L_{\tau(s)}(f_s)\right),
\end{equation}
where $f_t$ denotes the regression model after step $t$.

Since we are assuming joint realizability, we can define the minimum-norm interpolant
\begin{equation*}
	f^* := \argmin_{f \in \calH} \, \norm{f} \,\,\text{ s.t. }\, y_\tau = \calA_\tau f \,\,\text{for} \,\, \tau =1,\ldots, T .
\end{equation*}
By definition, $L_\tau(f^*) = 0$ for every $\tau$.
Therefore, in our case, $L_\tau(f)$ can also be interpreted as the (empirical) excess risk relative to $f^*$.

In this paper, we characterize the dynamics of $L_\tau(f_t)$ and $F(t)$ under the cyclic task ordering $\tau(t) := ((t-1) \bmod T) + 1$.
We shall first analyze the full learner in the ideal (yet unrealistic) case where an unbounded amount of memory is available, and all data points across all tasks may be used to form the solution.
In Section \ref{sec:coreset}, we shall analyze the proposed coreset learner, which is allowed to retain up to a constant budget of $m$ data points throughout learning.

\subsection{The Full Learner}
\label{sec:full}
When a continual kernel learner has unlimited memory, the learning procedure is a simple generalization of the linear regression setting.
The iterate at step $t$, after running KRR on the data for task $\tau(t)$, is given by
\begin{equation}\label{eq:step}
  f_t := \argmin_{f\in\Hc}\ L_{\tau(t)}(f)+\lam\nrm{f-f_{t-1}}^2 \, ,
\end{equation}
where $\lam>0$ is the ridge parameter and we initialize $f_0 = 0$.
Setting $\tau = \tau(t)$ for convenience, standard results on KRR show that the solution to (\ref{eq:step}) is
\begin{equation*}
    f_t = f_{t-1} + \calA_\tau^* (\calA_\tau \calA_\tau^* + n_\tau \lambda I)^{-1} (y_\tau - \calA_\tau f_{t-1}) \, .
\end{equation*}
By the joint realizability assumption we have  $y_\tau = \calA_\tau f^*$, and thus it follows that
\begin{equation} \label{eq:step-2}
    f_t - f^* = ( \calI_\calH - \calA_\tau^* (\calA_\tau \calA_\tau^* + n_\tau \lambda I)^{-1} \calA_\tau )( f_{t-1} - f^* ) \, .
\end{equation}
Using the identity $\calA^*(\calA\calA^* + \lambda I)^{-1} = (\calA^*\calA + \lambda \calI_\calH)^{-1} \calA^*$, one can show that
\[    \calI_\calH - \calA_\tau^* (\calA_\tau \calA_\tau^* + n_\tau \lambda I)^{-1} \calA_\tau 
    = \lambda (\Sigma_\tau + \lambda \calI_\calH)^{-1} \, ,
\]
where $\Sigma_\tau := \frac{1}{n_\tau} \calA_\tau^* \calA_\tau$ denotes the covariance operator of task $\tau$.
Substituting this into (\ref{eq:step-2}), we obtain the recurrence relation
\begin{equation}\label{eq:error}
  f_t-\fstar = \calR_{\tau(t)} (f_{t-1}-\fstar),
\end{equation}
where $\calR_\tau := \lambda (\Sigma_\tau + \lambda \calI_\calH)^{-1}$.

Therefore, the learning step (\ref{eq:step}) can be viewed as a damped projection toward the solution set $\calW_\tau := \{ f\in\calH : y_\tau=\calA_\tau f  \} = f^* + \mathrm{null}(\calA_\tau)$, which never increases the distance between the iterate $f_t$ and $f^*$.
Our analysis is a simple generalization of the projection view taken by \cite{evron2022catastrophic}.
As $\lam\to0$, the step \eqref{eq:step} becomes the orthogonal projection of $f_{t-1}$ onto $\calW_\tau$, with \eqref{eq:error} becoming \cite[(5)]{evron2022catastrophic}.

By \eqref{eq:error}, the error is multiplied at every step by a damped projection, which shrinks the part that the current task can see. The following theorem shows that, as a result, the learner converges geometrically to $\fstar$ and its forgetting vanishes.

\begin{theorem}[Full learner]\label{thm:full}
Let $\lam > 0$ and let the tasks be revisited cyclically. There is a $\gamma\in(0,1]$, depending on $\lam$, such that for every $t$ and every task $\tau$,
\begin{equation}\label{eq:full-rate}
\begin{gathered}
  \nrm{f_t-\fstar}\le(1-\gamma)^{\lfloor t/T \rfloor}\nrm{\fstar},\\
  L_\tau(f_t)\le\kappa^2(1-\gamma)^{2\lfloor t/T \rfloor}\nrm{\fstar}^2 .
\end{gathered}
\end{equation}
Consequently $F(t)\to0$.  
\end{theorem}

\begin{proof}[Proof sketch]
By \eqref{eq:error}, after $k$ cycles $f_{kT}-\fstar = -(\calR_T\cdots\calR_1)^k\fstar$, which is \cite[(7)]{evron2022catastrophic} with each projection replaced by a damped projection. Let $\mathcal U := \mathrm{span}\{k(\cdot,x_{\tau,i})\}$ be the span of the kernels at all of the data points across tasks. We first note that the solution of \eqref{eq:step} ensures that $f_t \in \mathcal U$ and the minimum-norm property ensures that $\fstar \in \mathcal U$. Therefore, by \eqref{eq:error}, we can restrict our attention to the action of the full-cycle operator $\calR_T\cdots\calR_1$ on $\mathcal U$, which it maps into itself. Each $\calR_\tau$ strictly decreases the norm of every function that does not vanish on the inputs of task $\tau$ and leaves every other function unchanged. A function whose norm is not decreased by a full cycle must therefore vanish at every data point, and is hence orthogonal to $\mathcal U$. Thus a full cycle strictly decreases the norm of every nonzero function in $\mathcal U$, and since $\mathcal U$ is finite-dimensional, $\nrm{\calR_T\cdots\calR_1}_{\mathcal U} := \max\{\nrm{\calR_T\cdots\calR_1u}: u\in\mathcal U,\ \nrm u = 1\} < 1$. Hence $\gamma := 1-\nrm{\calR_T\cdots\calR_1}_{\mathcal U} > 0$, which gives the first bound when $t = kT$. Since no $\calR_\tau$ increases the norm of the error, the bound then holds for every $t$.
The second follows from $|g(x)|\le\kappa\nrm g$ with $g = f_t-\fstar$.
\end{proof}

Theorem~\ref{thm:full} holds because the tasks are jointly realizable, which we illustrate in Fig.~\ref{fig:geom}. Every step moves the learner toward one of the solution sets $\calW_\tau$, and projects onto it in the limit as $\lam\to0$, which is the case shown by the dashed blue path. All of these sets contain $\fstar$, which in the figure is the intersection of $\calW_1$ and $\calW_2$. Each cycle therefore contracts the error $f_t-\fstar$ by at least a fixed factor, which is determined by $\lam$ and by the angles between the sets $\calW_\tau$.

The full learner achieves this at the cost of memory: each step adds a kernel at every point of the current task, and the learner must store every input that it sees.  A learner with \emph{limited} memory can represent only the functions in a fixed subspace of $\calH$, which in general does not contain $\fstar$ and may contain no function that fits every task.  As a result, the tasks ``compete'' and we can no longer expect the learner to converge.  We study this next for the simplest such learner.

\section{The Coreset Learner}\label{sec:coreset}
\begin{figure}[t]
\centering
\begin{tikzpicture}[scale=0.9, >=stealth, font=\footnotesize]
  \draw[thick] (2.14,-0.65) -- (3.2,2.6) node[above] {$\calW_1$};
  \draw[thick] (0.3,-0.109) -- (3.9,2.703) node[right] {$\calW_2$};
  \draw[thick, violet!70!black] (-0.2,-0.0425) -- (4.0,0.85) node[right] {$\Cc$};
  \draw[->, dashed, blue!60!black] (0,0) -- (2.126,-0.691);
  \draw[->, dashed, blue!60!black] (2.126,-0.691) -- (1.152,0.556);
  \draw[->, dashed, blue!60!black] (1.152,0.556) -- (2.399,0.151);
  \draw[->, dashed, blue!60!black] (2.399,0.151) -- (1.730,1.008);
  \draw[->, dashed, blue!60!black] (1.730,1.008) -- (2.587,0.729);
  \draw[->, dashed, blue!60!black] (2.587,0.729) -- (2.127,1.318);
  \draw[->, dashed, blue!60!black] (2.127,1.318) -- (2.716,1.126);
  \draw[->, dashed, blue!60!black] (2.716,1.126) -- (2.400,1.531);
  \fill (0,0) circle (1.2pt) node[below left] {$f_0$};
  \fill (3,2) circle (1.5pt) node[above left] {$\fstar$};
  \draw[dotted] (3,2) -- (3.277,0.697);
  \fill[gray] (3.277,0.697) circle (1.3pt) node[below,gray] {$\PC\fstar$};
  \fill[violet!70!black] (2.525,0.537) circle (1.4pt) node[above right=1pt] {$M_1$};
  \fill[violet!70!black] (0.605,0.129) circle (1.4pt) node[above left=-1.25pt] {$M_2$};
  \draw[->, orange!60!black] (0.605,0.129) to[bend left=40] (2.525,0.537);
  \draw[->, orange!60!black] (2.525,0.537) to[bend left=40] (0.605,0.129);
\end{tikzpicture}
\caption{Schematic in a two-dimensional $\Hc$ with two one-point tasks. The full learner (dashed, $\lam\to0$) alternates projections onto $\calW_1$ and $\calW_2$, which meet at $\fstar$, and converges. The coreset learner is confined to the line $\Cc$, where the best fits $M_1 = \calW_1\cap\Cc$ and $M_2 = \calW_2\cap\Cc$ differ: for $\lam\to0$ it alternates between them (arcs).} 
\label{fig:geom}
\end{figure}
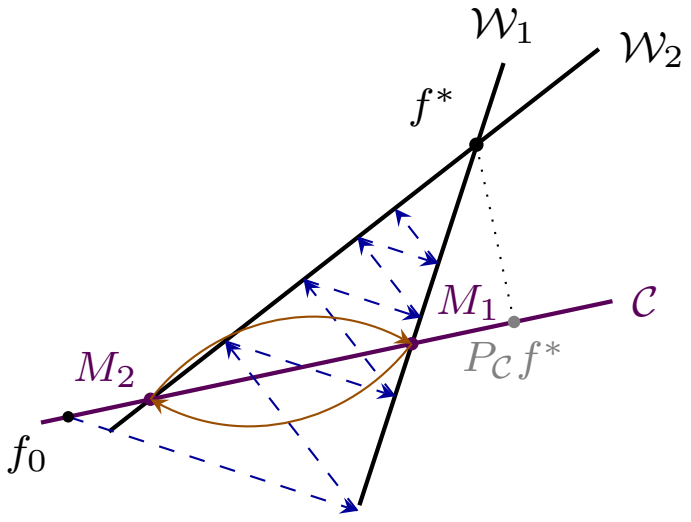

A \emph{coreset} is a subset $\nu_1,\dots,\nu_m$ of $m$ inputs chosen from the data. It determines the functions that the learner can represent, namely those in $\Cc := \mathrm{span}\{k(\cdot,\nu_1),\dots,k(\cdot,\nu_m)\}$, and the coreset learner is \eqref{eq:step} confined to $\Cc$:
\begin{equation}\label{eq:coreset-step}
  \fh_t := \argmin_{f\in\Cc}\ L_{\tau(t)}(f)+\lam\nrm{f-\fh_{t-1}}^2,
\end{equation}
where as before $\fh_0 = 0$.
Only the coreset and the $m$ coefficients of $\fh_t$ in the basis $k(\cdot,\nu_j)$ persist between tasks. For a single task, this is precisely the Nystr\"om approximation to KRR analyzed in \cite{bach2013sharp,alaoui2015fast,rudi2015less}. In this paper we consider a sequence of such approximations.

Confining the learner to $\Cc$ means that it can no longer recover $\fstar$, which in general does not lie in $\Cc$. The closest element of $\Cc$ is $\PC\fstar$, where $\PC$ denotes the orthogonal projection onto $\Cc$. The training procedure determines how close $\fh_t$ can get to $\PC\fstar$, and the coreset determines how close $\PC\fstar$ is to $\fstar$. We consider these in turn.

Fig.~\ref{fig:geom} shows how the geometry of training changes. Let $M_\tau := \argmin_{g\in\Cc}L_\tau(g)$ denote the set of best fits to task $\tau$ within $\Cc$. These sets play the role that the solution sets $\calW_\tau$ played for the full learner: each step of \eqref{eq:coreset-step} moves the learner toward one of them, and onto it in the limit as $\lam\to0$. However, whereas every $\calW_\tau$ contains $\fstar$, the sets $M_\tau$ need not share any point, because in general $\fstar$ does not lie in $\Cc$. In the figure, $M_1$ and $M_2$ are distinct points of the line $\Cc$, and the learner has no common point to converge to. As $\lam\to0$ it alternates between $M_1$ and $M_2$ (orange arcs), and for $\lam>0$ it settles into a cycle of two points that lie between them. We show in Section~\ref{sec:coreset-results} that in general the coreset learner converges to a cycle of $T$ functions, one for each task.

The picture also suggests what makes a coreset good. The cycle is small when the sets $M_\tau$ nearly meet, that is, when some function in $\Cc$ nearly fits every task, and the natural candidate is $\PC\fstar$. Its error on task $\tau$ comes entirely from the values that $\fstar-\PC\fstar$ takes on that task's inputs. Since $\fstar$ is not known when the coreset is chosen, we ask that these values be small for every function of unit norm, and measure what the coreset can miss on task $\tau$ via
\begin{equation}\label{eq:leak}
  \epsilon_\tau := \sup_{\nrm g\le1}\Big(\frac1{n_\tau} \norm[2]{\calA_\tau(g - P_\calC g)}^2 \Big)^{1/2}.
\end{equation}
Note that $L_\tau(\PC\fstar)\le\epsilon_\tau^2\nrm{\fstar}^2$, so when every $\epsilon_\tau$ is small, $\PC\fstar$ nearly fits every task.

Two properties of $\epsilon_\tau$ allow the coreset to be built one task at a time. First, $\epsilon_\tau$ depends exclusively on the coreset and the inputs of task $\tau$. Second, adding points to the coreset can only decrease every $\epsilon_\tau$. A task can therefore contribute its points when it is first encountered, using only its own data.

It remains to construct a coreset that makes $\epsilon_\tau$ small. While more sophisticated approaches are possible, we adopt one based on randomly sampling from the training data in proportion to a simple quantity that can be computed for each input. The intuition is that an input is worth including to the extent that the rest of the task data does not determine the fit there, and this is what the \emph{ridge leverage scores} of \cite{alaoui2015fast} measure. To define these, we let $K_\tau := \calA_\tau \calA_\tau^* \in \bbR^{n_\tau \times n_\tau}$ denote the kernel matrix corresponding to task $\tau$, i.e., the matrix with entries $(K_\tau)_{ij} = k(x_{\tau,i}, x_{\tau,j})$.
Given a level parameter $\mu > 0$, the ridge leverage score of $x_{\tau,i}$ within task $\tau$ is
\[
  \ell^\tau_i(\mu) := \big[K_\tau(K_\tau+n_\tau\mu I)^{-1}\big]_{ii},
\]
which measures how much the value at $x_{\tau,i}$ of a ridge fit to task $\tau$ depends on that point's own label $y_{\tau,i}$. The scores sum to the effective dimension $\deff^\tau(\mu) := \sum_{i=1}^{n_\tau} \ell^\tau_i(\mu)$ of the task, which roughly counts the eigenvalues of $K_\tau/n_\tau$ above $\mu$.
The following proposition restates for our setting the guarantee of \cite{alaoui2015fast} for the Nystr\"om method: a number of draws proportional to $\deff^\tau$ at the level $\mu = \epsilon^2/3$ guarantees that $\epsilon_\tau\le\epsilon$ for every task.

\begin{proposition}[Leverage-score coreset]\label{thm:coreset-size}
Fix a target $\epsilon>0$ and $\delta\in(0,1)$, and set $\mu := \epsilon^2/3$. For each task independently, draw $m_\tau$ points i.i.d.\ from the task with probabilities proportional to $\ell^\tau_i(\mu)$, and let the coreset be the union of the draws. If
\[
  m_\tau\ \ge\ 6\,\deff^\tau(\mu)\,\log(2Tn_\tau/\delta)\qquad\text{for every }\tau,
\]
then with probability at least $1-\delta$, $\epsilon_\tau\le\epsilon$ for every task.
\end{proposition}
\begin{proof}[Proof sketch]
Fix a task $\tau$, let $S$ denote the set of $m_\tau$ points drawn from it, and let $\widetilde K_\tau := K_{\tau S}K_{SS}^{\dagger}K_{\tau S}^\top$ denote the Nystr\"om approximation of $K_\tau$ from these points, where $K_{\tau S}$ contains the columns of $K_\tau$ indexed by $S$, $K_{SS}$ is the kernel matrix of the points in $S$, and $^\dagger$ denotes the pseudoinverse.
When the coreset is $S$, $\epsilon_\tau^2 = \nrm{K_\tau-\widetilde K_\tau}/n_\tau$, where $\|\cdot\|$ denotes the spectral norm. Since adding the points from the other tasks can only decrease $\epsilon_\tau$, it suffices to show that $\nrm{K_\tau-\widetilde K_\tau}\le3n_\tau\mu = n_\tau\epsilon^2$ with probability at least $1-\delta/T$ and to take a union bound over the tasks. This is the guarantee of \cite{alaoui2015fast} for leverage-score sampling, which has two parts.
A deterministic bound \cite[Lemma~1]{alaoui2015fast} shows that $\nrm{K_\tau-\widetilde K_\tau}\le n_\tau\mu/(1-t)$ whenever the drawn columns satisfy a spectral approximation condition with tolerance $t<1$. A matrix Bernstein inequality \cite[Thm.~2]{alaoui2015fast} shows that this condition holds with $t = 2/3$ and probability at least $1-\delta/T$  when $m_\tau$ is as stated.
\end{proof}

The coreset generated by the procedure above has on the order of $\log(TN/\delta)\sum_\tau\deff^\tau(\epsilon^2/3)$ points. Because each task is sampled using only its own data, structure shared by several tasks is sampled again by each of them. If we could instead sample from all of the data at once, the number of points required would be governed by the effective dimension of the pooled data, which can be smaller than the sum of the effective dimensions of the tasks, but by at most a factor of $T$. The two coincide when the tasks share no structure. We return to this redundancy in Section~\ref{sec:discussion}.

\section{Error and Forgetting Analyses}\label{sec:coreset-results}
We now turn to the error and forgetting of the coreset learner. Our analysis parallels that of the full learner in Section~\ref{sec:full}: we show that each step is again a damped projection, and then track the distance from the learner to a fixed reference point. We start with the observation that ridge regression constrained to a subspace is ordinary ridge regression in which the data are seen only through that subspace. Concretely, for each task $\tau$ let $\hat{\calA}_\tau := \calA_\tau\PC$, which samples the part of a function that lies in $\Cc$. Since $\fh_{t-1}\in\Cc$, the step \eqref{eq:coreset-step} can be rewritten, with $\tau = \tau(t)$ as in Section~\ref{sec:full}, as
\begin{equation} \label{eq:coreset-step-alt}
    \fh_t = \argmin_{f\in\calH}\ \frac{1}{n_\tau} \norm[2]{y_\tau - \hat{\calA}_\tau f}^2 + \lam\nrm{f-\fh_{t-1}}^2 \, .
\end{equation}
This has the form of the KRR step \eqref{eq:step}, and the same steps as in Section~\ref{sec:full} give
\begin{equation} \label{eq:coreset-step-alt-2}
    \fh_t = \fh_{t-1} + (\hat{\calA}_\tau^* \hat{\calA}_\tau + n_\tau\lambda \calI_\calH)^{-1} \hat{\calA}_\tau^* \calA_\tau (\fstar - \fh_{t-1}) \, .
\end{equation}

As discussed in Section~\ref{sec:coreset}, the error of the coreset learner depends on how close the iterates $\fh_t$ get to $\PC\fstar$ and on how close $\PC\fstar$ is to $\fstar$. This motivates the decomposition
\begin{equation*}
    \fh_t - \fstar \,\,\, = \,\,\, \underbrace{(\fh_t - \PC\fstar)}_{\text{error within $\Cc$}} \,\,\, + \,\,\, \underbrace{(\PC\fstar - \fstar)}_{\text{what $\Cc$ misses}} \, .
\end{equation*}
The second term is controlled by the coreset construction of Section~\ref{sec:coreset}, so our effort goes into the first. Let $u_t := \fh_t-\PC\fstar$. Substituting $\fstar-\fh_{t-1} = (\fstar-\PC\fstar)-u_{t-1}$ into \eqref{eq:coreset-step-alt-2} gives the counterpart of \eqref{eq:error} for the coreset learner:
\begin{equation*}
    u_t = \hat{\calR}_{\tau(t)} u_{t-1} + w_{\tau(t)} \, ,
\end{equation*}
where, for each task $\tau$,
\begin{align*}
    \hat\calR_\tau &:= \lam\,(\hat{\Sigma}_\tau+\lam \calI_\calH)^{-1} \, , \\
    w_\tau &:= (\hat{\calA}_\tau^* \hat{\calA}_\tau + n_\tau \lambda \calI_\calH)^{-1} \hat{\calA}_\tau^* \calA_\tau(\fstar - \PC\fstar) \, ,
\end{align*}
and $\hat{\Sigma}_\tau := \frac{1}{n_\tau} \hat{\calA}_\tau^* \hat{\calA}_\tau = \PC\Sigma_\tau\PC$. The operator $\hat{\calR}_\tau$ is again a damped projection, and $w_\tau$ is an error term that arises because the tasks are not jointly realizable within $\Cc$: a step on task $\tau$ that starts at $\PC\fstar$ ends at $\PC\fstar+w_\tau$. We show in the proof sketch of Theorem~\ref{thm:coreset-err} that $w_\tau$ is small when $\epsilon_\tau$ is small.

As in the proof of Theorem~\ref{thm:full}, with $\Cc$ in place of $\mathcal U$, we define $\hat\gamma := 1-\nrm{\hat\calR_T\cdots\hat\calR_1}_\Cc$. The same argument shows that $\hat\gamma\in(0,1]$: a function in $\Cc$ whose norm is not decreased by a full cycle must vanish at every data point, and in particular at every coreset point, so it is orthogonal to $\Cc$ and hence zero.
\begin{theorem}[Error]\label{thm:coreset-err}
Let $\lam>0$, let the tasks be revisited cyclically, and suppose that $\epsilon_\tau\le\epsilon$ for every task.
For every task $\tau$ and every $t$, the coreset learner satisfies
  \begin{equation}\label{eq:AM-like}
    \sqrt{L_\tau(\fh_t)}\ \le\ \kappa(1-\hat{\gamma})^{\lfloor t/T \rfloor}\norm{f^*} +\kappa H+ \epsilon_\tau\nrm{\fstar} \, ,
  \end{equation}
  where
  \begin{equation} \label{eq:horizon}
    H := \frac{T\,\epsilon\,\nrm{\fstar}}{\hat\gamma\sqrt\lam} \, .
  \end{equation}
\end{theorem}
\begin{proof}[Proof sketch]
We first bound the size of $w_\tau$ and then that of $u_t$. For every task $\tau$, $\norm[2]{\calA_\tau(\fstar - \PC\fstar)} \leq \sqrt{n_\tau}\, \epsilon_\tau \nrm{\fstar}$ by \eqref{eq:leak}, and the operator $(\hat{\calA}_\tau^* \hat{\calA}_\tau + n_\tau \lambda \calI_\calH)^{-1} \hat{\calA}_\tau^*$, which maps the labels of a KRR problem to its solution, has norm at most $1/(2\sqrt{n_\tau \lambda})$. Therefore
\begin{equation*}
    \nrm{w_\tau} \leq \frac{\epsilon_\tau \nrm{\fstar}}{2\sqrt{\lambda}} \leq \frac{\epsilon \nrm{\fstar}}{2\sqrt{\lambda}} \, .
\end{equation*}
Over each cycle, $u_t$ accumulates $T$ such error terms, one for each task, and what was there at the start of the cycle is contracted by $1-\hat{\gamma}$. Consequently,
\begin{equation*}
    \norm{u_{kT}} \leq (1-\hat{\gamma})\norm{u_{(k-1)T}} + \frac{T \epsilon \, \norm{f^*}}{2\sqrt{\lambda}} \, .
\end{equation*}
Solving this recurrence with $\norm{u_0} = \norm{P_\calC f^*} \leq \norm{f^*}$ gives $\norm{u_{kT}} \leq (1-\hat{\gamma})^{k} \norm{f^*} + H/2$ at the end of every cycle. Any other step $t$ follows the last complete cycle by fewer than $T$ steps, which together add at most $T\epsilon\norm{f^*}/(2\sqrt{\lambda}) \leq H/2$. Hence, for all $t$,
\begin{equation} \label{eq:err-bound-u}
    \norm{u_{t}} \leq (1-\hat{\gamma})^{\lfloor t/T \rfloor} \norm{f^*} + H \, .
\end{equation}
Finally, for every task $\tau$, set $|f|_\tau := ( \frac{1}{n_\tau} \norm[2]{\calA_\tau f}^2 )^{1/2}$, which satisfies the triangle inequality.
From this we have
\begin{equation*}
    \sqrt{L_\tau(\hat{f}_t)} = |\hat{f}_t - f^*|_\tau \leq |\hat{f}_t - P_\calC f^*|_\tau + |P_\calC f^* - f^*|_\tau \, .
\end{equation*}
The first term can be bounded with (\ref{eq:err-bound-u}) and the property $|f|_\tau \leq \kappa \norm{f}$.
The second term is at most $\epsilon_\tau \norm{f^*}$ by the definition of $\epsilon_\tau$.
Combining these bounds gives the desired result.
\end{proof}
\begin{theorem}[Forgetting] \label{thm:coreset-fgt}
Let $\lam>0$, let the tasks be revisited cyclically, and suppose that $\epsilon_\tau\le\epsilon$ for every task. Let $H$ be given by \eqref{eq:horizon}.
For each $j\in\{1,\dots,T\}$, as $k\to\infty$ the function $\fh_{kT+j}$ converges geometrically, at rate $1-\hat\gamma$, to a function $\gh^{(j)}$, and $F(kT+j)$ converges to
  \begin{equation}\label{eq:bwt-limit}
    F_{j,\infty} := \frac1T\sum_{\tau=1}^T\big[L_\tau(\gh^{(j)})-L_\tau(\gh^{(\tau)})\big],
  \end{equation}
  which satisfies $|F_{j,\infty}|\le4\kappa\big(\kappa+\sqrt\lam/T\big)H^2$.
\end{theorem}
\begin{proof}[Proof sketch]
The map from $\fh_{kT}$ to $\fh_{(k+1)T}$ is affine with a linear part of norm $1-\hat\gamma<1$, so it has a unique fixed point $\gh^{(T)}$ to which these iterates converge geometrically. For $j<T$, let $\gh^{(j)}$ denote the result of $j$ further steps from $\gh^{(T)}$. Since no step increases distances within $\Cc$, $\fh_{kT+j}$ converges to $\gh^{(j)}$ at the same rate for every $j$, and the summands of \eqref{eq:bwt} become $T$-periodic in the limit.
Since $\gh^{(j)}$ is the limit of $\fh_{kT+j}$ and (\ref{eq:err-bound-u}) holds for each $\fh_{kT+j}$, we get $\nrm{\gh^{(j)}-\PC\fstar}\le H$.
As a result, $\nrm{\gh^{(j)}-\gh^{(\tau)}}\le2H$ and
\begin{align}
    \sqrt{L_\tau(\gh^{(j)})} &\leq |\hat{g}^{(j)} - P_\calC f^*|_\tau + |P_\calC f^* - f^*|_\tau \nonumber \\
    &\leq \kappa H+\epsilon\nrm{\fstar} \, . \label{eq:fgt-itm-2}
\end{align}
To derive the bound on $|F_{j,\infty}|$, we note that
\begin{equation} \label{eq:fgt-itm-3}
    |L_\tau(a) - L_\tau(b)| \leq \kappa \norm{a-b} (\sqrt{L_\tau(a)} + \sqrt{L_\tau(b)})
\end{equation}
for any $a,b \in \calH$, which follows from factoring the difference of squares and applying the reverse triangle inequality for $|\cdot|_\tau$.
Combining $\nrm{\gh^{(j)}-\gh^{(\tau)}}\le2H$, (\ref{eq:fgt-itm-2}), (\ref{eq:fgt-itm-3}), and $\epsilon\nrm\fstar\le H\sqrt\lam/T$, we obtain $|F_{j,\infty}| \leq 4\kappa(\kappa+\sqrt{\lambda}/T)H^2$.
\end{proof}

In these theorems, $H$ bounds the error that accumulates over a cycle because each task prefers a different solution within the coreset span. It gives one of the two terms in the bound of Theorem~\ref{thm:coreset-err} that do not vanish; the other, $\epsilon_\tau\nrm\fstar$, is due to the part of $\fstar$ that the coreset span cannot represent. Both scale with $\epsilon$, which Proposition~\ref{thm:coreset-size} lets us make small at the cost of a larger coreset. Similarly, Theorem~\ref{thm:coreset-fgt} shows that the forgetting does not vanish in the limit, but is at most of order $H^2$.

\section{Discussion}\label{sec:discussion}
The coreset construction of Proposition~\ref{thm:coreset-size} is simple but has two obvious limitations: each task is sampled without regard to what earlier tasks have already contributed, so structure shared between tasks is paid for once per task, and the size of the coreset is fixed in advance. One way to address both would be to decide whether to add each incoming point on the basis of the current coreset. For example, we could keep a point with a probability determined by an estimate of its ridge leverage score computed from the current coreset, as in sequential Nystr\"om sampling \cite{calandriello2017distributed}, or add a point only when $k(\cdot,x)$ is far from $\Cc$, as in the approximate linear dependence rule of \cite{engel2004kernel}. We expect that such a construction could control $\epsilon_\tau$ with a coreset whose size is closer to the effective dimension of the pooled data than to the sum of the effective dimensions of the tasks, and which grows only as long as new tasks contribute new structure. Our analysis assumes a fixed coreset and a cyclic task ordering, however, and extending it to coresets that change during training or to other orderings is left for future work.

Finally, we have treated forgetting as something to avoid, as is standard in the literature.  However, when memory is finite our analysis suggests a more qualified view. The coreset learner incurs an error at every step that it cannot avoid, because no function in its span fits every task. These errors remain bounded, instead of accumulating, only because each step also partly erases the effect of the steps before it, which is itself a form of forgetting. Whether, and when, forgetting \emph{helps} such a learner is a question that deserves study.

\bibliographystyle{IEEEtran}
\bibliography{asilomar_paper_v4_refs}

\end{document}

%% file: commands.tex
\usepackage{bm}

\newcommand{\bbR}{\mathbb{R}}

\newcommand{\calA}{\mathcal{A}}

\newcommand{\calC}{\mathcal{C}}
\newcommand{\calH}{\mathcal{H}}
\newcommand{\calI}{\mathcal{I}}

\newcommand{\calR}{\mathcal{R}}

\newcommand{\calW}{\mathcal{W}}

\newcommand{\norm}[2][]{\lVert #2 \rVert_{#1}}